\documentclass[10pt,a4paper,twocolumn]{article}

\usepackage[T1]{fontenc}
\usepackage[utf8]{inputenc}
\usepackage{lmodern}
\usepackage[a4paper,left=18mm,right=18mm,top=20mm,bottom=22mm,columnsep=6mm]{geometry}
\usepackage{graphicx}
\usepackage{amsmath,amssymb,amsfonts}
\usepackage{booktabs,array,tabularx,makecell,multirow}
\usepackage[numbers,sort&compress,square]{natbib}
\usepackage{microtype}
\usepackage{stfloats}
\usepackage{url}
\usepackage[hidelinks]{hyperref}

\hypersetup{
  pdftitle={Few-Shot Sign Language Recognition via Dynamic Text and Sequential Label Pairing},
  pdfauthor={Trong Tran Van; Hoai Nam Vu; Duc Cuong Pham; Manh Dung Nguyen; Dat Tran-Anh; Cuong Pham},
  pdfsubject={Few-shot sign language recognition},
  pdfkeywords={Sign Language, Contrastive Learning, Few-Shot Learning}
}

\title{Few-Shot Sign Language Recognition via Dynamic Text and Sequential Label Pairing}
\author{%
  \normalsize Trong Tran Van\textsuperscript{1}, Hoai Nam Vu\textsuperscript{1,3}, Duc Cuong Pham\textsuperscript{1}\\[3pt]
  \normalsize Manh Dung Nguyen\textsuperscript{1}, Dat Tran-Anh\textsuperscript{2}, Cuong Pham\textsuperscript{1,*}\\[8pt]
  \parbox{0.97\textwidth}{\centering\small
    \textsuperscript{1}Faculty of Artificial Intelligence, Posts and Telecommunications Institute of Technology, Vietnam\\[3pt]
    \textsuperscript{2}Faculty of Information Technology, Thuyloi University, Vietnam\\[3pt]
    \textsuperscript{3}Young Innovation Research Laboratory on Digital Technology (YIRLoDT),\\
    Posts and Telecommunications Institute of Technology, Vietnam\\[5pt]
    \textsuperscript{*}Corresponding author: \href{mailto:cuongpv@ptit.edu.vn}{\texttt{cuongpv@ptit.edu.vn}}
  }%
}
\date{}

\begin{document}
\raggedbottom

% Full-width title and abstract above the two-column body.
\twocolumn[{%
\begin{@twocolumnfalse}
\maketitle
\begin{abstract}
Current multimodal contrastive learning frameworks for Sign Language Recognition (SLR) might often face on challenges such as complex, semantically imbalanced, and high-dimensional video kinematics that are supervised by sparse and static text glosses. Those might limit the learning of fine-grained physical movements, degrading representation quality in low-resource scenarios. To address these challenges, we propose DPSign-FL, a novel few-shot framework that incorporates dense semantic grounding with sequential context modeling. During pre-training, DPSign-FL replaces conventional isolated glosses with detailed textual descriptions of physical actions, injecting fine-grained supervision into the multimodal latent space. For the few-shot fine-tuning phase, we introduce a Label Pairing strategy combined with Cosine-based Prototypical Networks. By synthesizing pseudo-continuous context from isolated signs, this approach enforces sequential boundary awareness and effectively disentangles visually similar kinematic sequences (homophenes). Furthermore, to empirically evaluate our framework on a genuinely low-resource language, we introduce the Text-Based Vietnamese Sign Language (TB-VSL) dataset, the first SLR benchmark featuring explicit physical action descriptions. Extensive experiments demonstrate that DPSign-FL establishes a new state-of-the-art across multiple benchmarks. Notably, the proposed method outperforms the leading baseline on WLASL by an absolute margin of 14.85\% (achieving 88.11\% in the 5-way 5-shot setting) and yields highly competitive accuracy on the LSA64 and TB-VSL datasets. To facilitate reproducibility, our source code and dataset will be made publicly available upon acceptance.

\end{abstract}
\begin{center}
\end{center}
\vspace{6pt}
\end{@twocolumnfalse}
}]

\section{Introduction}

Sign Language (SL) is the primary mode of communication for over 70 million deaf and hard-of-hearing individuals worldwide, encompassing more than 300 distinct sign languages currently in use \citep{who2024deafness}. The development of Sign Language Recognition (SLR) systems is essential for breaking down communication barriers and expanding technological accessibility for the deaf community. However, the majority of contemporary deep learning models are highly data-dependent, requiring massive amounts of annotated data for effective training \citep{charuka2023sign, rastgoo2021sign}. This creates a major challenge for low-resource sign languages, such as Vietnamese Sign Language, where large-scale data collection and annotation are prohibitively expensive and labor-intensive.

Recently, multimodal pre-training paradigms, such as CLIP \citep{CLIP}, have advanced the field by learning a joint embedding space that aligns visual and textual modalities. Building on this, architectures like SignCLIP \citep{jiang2024signclip} have been proposed to align sign language videos with corresponding texts via contrastive learning. While effective, these approaches still face a fundamental limitation: an inherent \textit{information asymmetry} between the two modalities. A sign language video typically spans several seconds, containing a dense sequence of complex kinematics, spatial coordinates, and facial expressions. In contrast, the ground-truth text is often limited to a static, single gloss. This semantic sparsity prevents the text encoder from providing sufficiently detailed supervisory signals, which restricts the video encoder's capacity to learn fine-grained kinematic features.

To address the scarcity of annotated data, Few-Shot Learning (FSL) combined with Prototypical Networks \citep{snell2017prototypical} has proven highly effective for low-resource sign languages \citep{charuka2023sign}. However, most current research remains focused on Isolated SLR. Compared to real-world continuous signing \citep{nunez2023survey}, this isolated paradigm presents two major limitations. First, modeling signs in isolation frequently leads to \textit{Kinematic Ambiguity} due to the prevalence of kinematic homophenes---distinct signs with different meanings but nearly identical initial handshapes and trajectories \citep{intro_dong_hinh}. Second, there is a \textit{Lack of Sequential Boundary Awareness}. Training strictly on temporally segmented videos deprives the model of natural temporal context \citep{mertz2024coarticulation}, preventing it from recognizing the physical transition points that are necessary for distinguishing consecutive signs in continuous settings.

To address these challenges, we propose a novel multimodal learning framework designed to improve SLR performance for low-resource languages. Notably, the main contributions of this work are summarized as follows:

\vspace{0.1cm} 
\begin{itemize} 
    \item \textbf{Pre-training with Dense Semantic Supervision:} We propose substituting static glosses with dynamic descriptive texts during the contrastive learning phase. This strategy utilizes Vision-Language Models (VLMs) to guide the Video Encoder to learn detailed and precise kinematic features, addressing the information asymmetry problem.
    
    \item \textbf{Few-Shot Learning with Sequential-Simulating Label Pairing:} We introduce a Label Pairing strategy built upon Cosine-based Prototypical Networks. By concatenating isolated signs, the system creates a synthetic sequential context. This acts as a robust regularization mechanism to explicitly disambiguate kinematic homophenes and enforce sequential boundary awareness.
    
    \item \textbf{The TB-VSL Dataset:} We construct and open-source the Text-Based Vietnamese Sign Language (TB-VSL) dataset, the first of its kind to be annotated with fine-grained dynamic physical descriptions. This serves as a vital resource to address data scarcity in low-resource sign languages and establishes a benchmark for future cross-lingual SLR research.
\end{itemize}

The remainder of the paper is structured as follows. Section 2 presents related work, while the details of our proposed method are represented in Section 3. Next, the dataset collection and annotation is presented in Section 4, and the conduction of empirical experiments to evaluate our method is represented in Section 5. Finally, the paper concludes with Section 6.
\section{Related Work}

Sign Language Recognition (SLR) is fundamentally a representation learning problem that aims to decode spatio-temporal features from human movement sequences \citep{adaloglou2021comprehensive}. Traditionally, many SLR systems have processed RGB video streams using 3D Convolutional Neural Networks (3D-CNNs). Architectures such as C3D \citep{tran2015learning}, I3D \citep{carreira2017quo}, and S3D \citep{xie2018rethinking} have established strong baselines due to their ability to extract spatial and temporal features simultaneously. However, processing raw pixels introduces high computational costs and makes these models sensitive to background noise and illumination changes. Consequently, current research is shifting towards skeleton-based recognition \citep{jiang2021skeleton}. By combining precise keypoint tracking tools like MediaPipe \citep{lugaresi2019mediapipe} with Spatial-Temporal Graph Convolutional Networks (ST-GCN) \citep{yan2018spatial} or adaptive graph convolutional networks \citep{shi2020skeleton}, skeleton data provides a compact, environment-invariant representation well-suited for modeling motion trajectories.

Regarding signal supervision, most existing SLR systems face the gloss bottleneck \citep{wong2024sign2gpt} by relying on discrete labels, which omit detailed kinematic and expressive information. The development of vision-language foundation models like CLIP \citep{CLIP} has introduced contrastive learning \citep{gao2025structure} to the sign language domain. Models such as SignCLIP \citep{jiang2024signclip} align the representation spaces of video and text. However, relying on static single glosses (e.g., \textit{<apple>}) or concise prompts creates an \textit{information asymmetry} between the detail-rich video stream and the sparse text labels. To address this limitation, we utilize Vision-Language Models (VLMs) guided by core phonological parameters to automatically generate \textit{Dynamic Descriptive Texts}, providing dense semantic supervision.

For low-resource sign languages \citep{katilmics2023double}, Few-Shot Learning (FSL) \citep{wang2020generalizing, feng2019few} combined with metric-learning architectures like Prototypical Networks \citep{snell2017prototypical} or Matching Networks \citep{vinyals2016matching} is a highly effective approach. Recently, FSL has often been applied to SLR to handle limited training data \citep{charuka2023sign}. However, a major limitation of current few-shot SLR systems is their focus on isolated, temporally segmented videos (Isolated SLR). This approach removes natural temporal context, making models vulnerable to \textit{kinematic homophenes} \citep{mertz2024coarticulation}---signs with identical initial handshapes and trajectories but different meanings. While existing literature often addresses this ambiguity through complex attention modules \citep{hu2023kinematic}, we propose a data-level approach: the \textit{Label Pairing} strategy. By concatenating isolated signs, our method acts as a geometric regularizer to disambiguate kinematics and help bridge the gap between Isolated SLR (ISLR) and Continuous SLR (CSLR).
\section{Methodology}
\subsection{Overview}
\begin{figure*}[tbp]
    \centering
    \includegraphics[width=\textwidth]{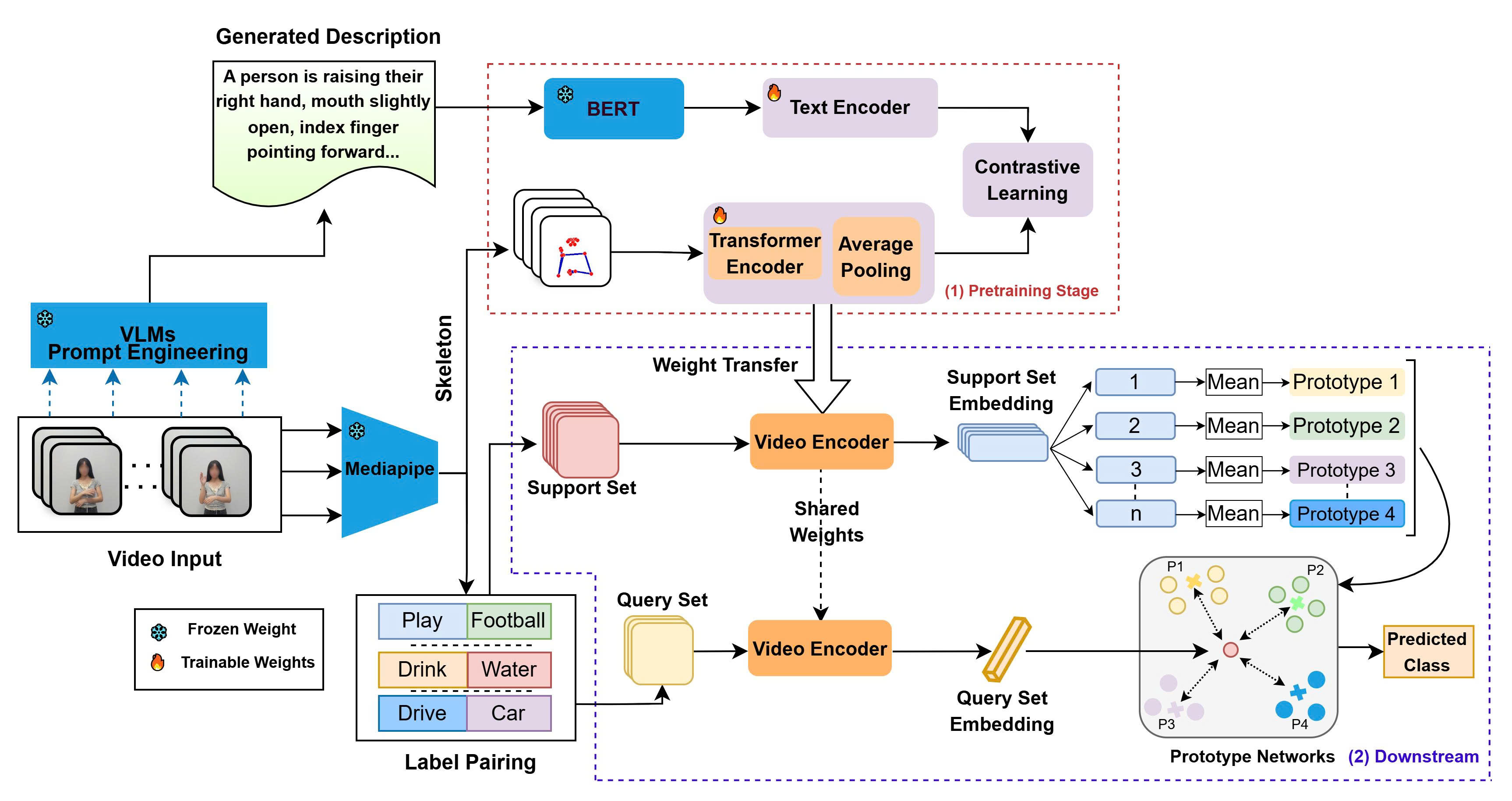}
    \caption{The overall architecture of the \textbf{DPSign-FL} framework, illustrating its two tightly coupled phases: Multimodal Contrastive Pre-training (leveraging dynamic texts) and Few-Shot Prototypical Networks (utilizing Label Pairing).}
    \label{fig:pipeline}
\end{figure*}

To address the Few-Shot Sign Language Recognition (SLR) problem under conditions of severe annotated data scarcity, we propose DPSign-FL, a novel multimodal framework that integrates skeleton-based kinematics with dynamic descriptive texts. The overall architecture and processing pipeline of DPSign-FL are illustrated in detail in Figure~\ref{fig:pipeline}. The framework is systematically structured into two independent yet tightly coupled training phases:

\vspace{0.15cm}
\noindent\textbf{1. Multimodal Contrastive Pre-training:} In this initial phase, DPSign-FL learns to align two fundamentally heterogeneous data modalities into a joint latent space. Specifically, the kinematic coordinate sequences of the signer (Video Encoder) and the expert-verified texts detailing the physical action sequence (Text Encoder) are pulled together via Contrastive Learning. This mechanism compels the video encoder to capture semantically rich spatio-temporal features without relying on expensive, labor-intensive frame-level annotations.

\vspace{0.15cm}
\noindent\textbf{2. Few-Shot Prototypical Networks with Label Pairing:} Following pre-training, the optimized Video Encoder is retained as a robust feature extractor for downstream few-shot classification tasks. Rather than fine-tuning on temporally segmented, isolated signs, DPSign-FL employs a Label Pairing strategy that concatenates independent video sequences to synthesize a continuous context. These paired representations are subsequently projected into a Prototypical Network and classified based on Cosine similarity. This specific architectural design explicitly forces the model to develop sequential boundary awareness, thereby establishing sharp decision boundaries to effectively disambiguate kinematic homophenes.

\subsection{Multimodal Contrastive Pre-training}

\subsubsection{Skeleton Extraction}
Representing data in the form of skeleton coordinates provides computational efficiency and robustness to domain shifts \citep{yan2018spatial, rastgoo2020hand}. Let an input video $V$ consist of $T$ frames, such that $V=\{I_1, I_2, \dots, I_T\}$. At each frame $I_t$, the MediaPipe Holistic framework \citep{lugaresi2019mediapipe} estimates a set of 3D keypoint coordinates $p_{t,i} = (x_{t,i}, y_{t,i}, z_{t,i}) \in \mathbb{R}^3$.

To eliminate redundant kinematic noise \citep{jiang2024signclip}, we streamline the data down to $K=203$ core keypoints (by discarding the lower body and simplifying the dense facial mesh). At each time step $t$, the coordinates of these selected keypoints are flattened into a raw feature vector $x_{\text{raw}}^{(t)} \in \mathbb{R}^{D_{in}}$, where $D_{in} = 203 \times 3 = 609$. Consequently, the entire input video sequence is represented as a matrix $X_{\text{raw}} \in \mathbb{R}^{T \times D_{in}}$.

\subsubsection{Dynamic Descriptive Text Representation}

In multimodal learning frameworks, the text stream serves as the core supervisory signal to guide and align the representation space of the video stream. However, relying on static single glosses (e.g., $y_{\text{gloss}}$) introduces an inherent information asymmetry: while the video sequence encodes complex spatio-temporal features, the corresponding text label is highly sparse, limiting its capacity to act as an effective supervisory signal.

To address this limitation, we propose the Dynamic Descriptive Text strategy, implemented via an automated pipeline utilizing Vision-Language Models (VLMs). Formally, let $V = \{I_1, I_2, \dots, I_T\}$ denote an input video sequence. To ensure that the VLM generates descriptions grounded in actual physical movements and to mitigate language hallucinations, we structure our prompt engineering around a set of core phonological parameters $\Phi$, comprising four components:
\begin{equation}
    \Phi = \{\phi_{\text{handshape}}, \phi_{\text{location}}, \phi_{\text{movement}}, \phi_{\text{face}}\}
\end{equation}
which correspond to handshape, relative location, movement trajectory, and facial expression, respectively.

\begin{figure*}[tbp]
    \centering
    \includegraphics[width=\textwidth]{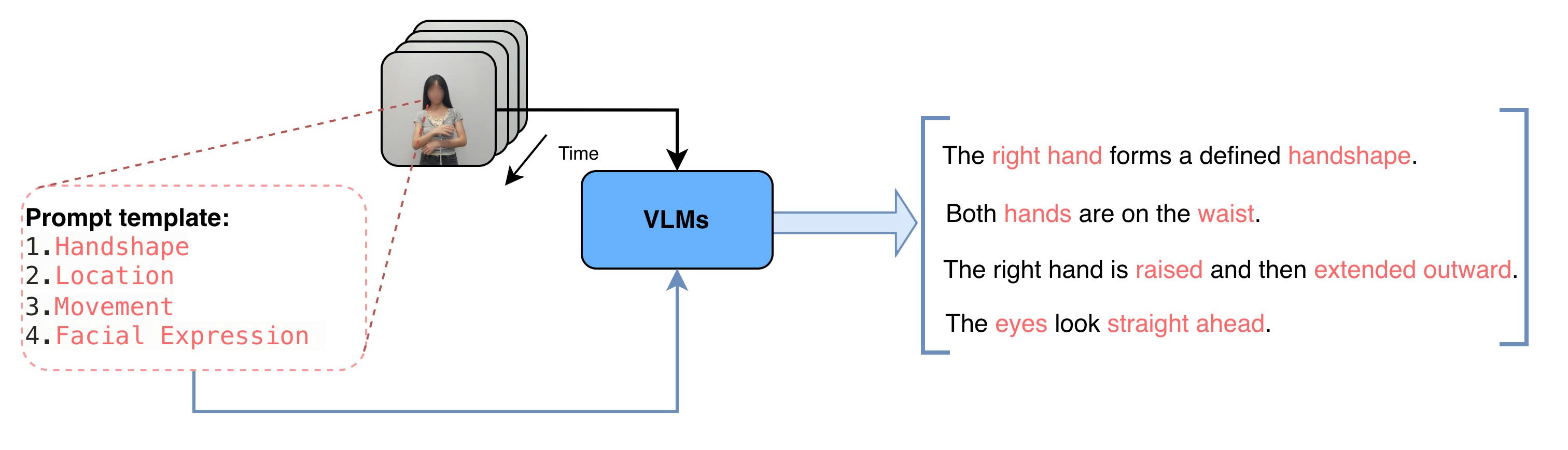}
    \caption{Illustration of the Dynamic Descriptive Text strategy. The function $\mathcal{F}_{\text{VLM}}$ maps the input video $\mathbf{V}$ to the descriptive text $\mathbf{T}_{\text{dyn}}$ conditioned on the phonological parameter set $\Phi$, which is subsequently verified by experts to provide dense semantic supervision for the training process.}
    \label{fig:prompt}
\end{figure*}

Conditioned on the set $\Phi$, a structured prompt $\mathcal{P}(\Phi)$ is formulated to guide the model. Consequently, the descriptive text generation process is mathematically defined as a mapping function $\mathcal{F}_{\text{VLM}}(\cdot)$ from the video space to the natural language space:
\begin{equation}
    T_{\text{dyn}} = \mathcal{F}_{\text{VLM}}\big(V, \mathcal{P}(\Phi)\big)
\end{equation}
where $T_{\text{dyn}}$ represents a complete sentence describing the physical action sequence executed by the signer (as illustrated in Figure~\ref{fig:prompt}). 

To ensure the linguistic validity and physical fidelity of these annotations during the dataset construction phase, we employ a human-in-the-loop quality control mechanism. Specifically, every VLM-generated description $T_{\text{dyn}}$ is independently reviewed and refined by two sign language experts before being finalized.

Instead of aligning against the static $y_{\text{gloss}}$, this strategy utilizes the expert-verified $T_{\text{dyn}}$ as the input for the Text Encoder. This mechanism forces the video encoder $f_{\theta_v}(\cdot)$ to attend to fine-grained motion trajectories, providing dense semantic supervision for the contrastive learning process.

\subsubsection{Multimodal Encoder Architecture}

During the pre-training stage, the architecture is formulated as a dual-encoder framework: one branch processes the skeleton coordinate sequence (Video Encoder), while the parallel branch processes the dynamic descriptive text (Text Encoder). The objective of this structure is to align these two heterogeneous data modalities into a joint latent space.

\noindent\textbf{Video Encoder:} As illustrated in Figure~\ref{fig:pipeline}, the Video Encoder processes the skeleton coordinate matrix $X_{\text{raw}} \in \mathbb{R}^{T \times D_{in}}$ (formulated in Section~3.2.1). 

\noindent To match the dimensionality of this sequence with the text encoder's latent space, $X_{\text{raw}}$ is first passed through a Spatial Projection Block utilizing a Multi-Layer Perceptron (MLP). This block applies a linear transformation followed by layer normalization and a non-linear activation function to each frame:
\begin{equation}
x^{(t)}_v = W_2 \big( \mathrm{GELU}(\mathrm{LayerNorm}(W_1 x^{(t)}_{\text{raw}} + b_1)) \big) + b_2
\end{equation}
where $W_1 \in \mathbb{R}^{d \times 609}$ and $W_2 \in \mathbb{R}^{d \times d}$ are weight matrices, $b_1, b_2$ are bias vectors, and $d = 768$ is the hidden size.

\noindent Following the spatial mapping, the resulting sequence of vectors:
\begin{equation}
X_v = [x_v^{(1)}, x_v^{(2)}, \dots, x_v^{(T)}]^T \in \mathbb{R}^{T \times d}
\end{equation}
is treated as a sequence of video tokens. Since Transformer networks lack inherent sequential awareness, a Positional Encoding matrix $E_{pos} \in \mathbb{R}^{T \times d}$ is added to $X_v$ to preserve the temporal kinematics: $X'_v = X_v + E_{pos}$.

\noindent Finally, the sequence $X'_v$ is fed into a Transformer Encoder (comprising 12 Self-Attention layers), denoted as $f_{\theta_v}(\cdot)$. The global feature vector representing the video clip, $z_v \in \mathbb{R}^{d}$, is computed via average pooling along the temporal axis:
\begin{equation}
z_v = \mathrm{Avg}\bigl(f_{\theta_v}(X'_v)\bigr)
\end{equation}

\vspace{0.15cm}
\noindent \textbf{Text Encoder:}
On the parallel branch, the input text stream is the Dynamic Descriptive Text sentence $T_{\text{dyn}}$ generated by the VLM (Figure~\ref{fig:prompt}). First, this sentence is tokenized into a sequence of $L$ tokens:
\begin{equation}
T_{in} = [w_1, w_2, \dots, w_L]
\end{equation}

\noindent Initially, the sequence $T_{in}$ is mapped through word embeddings and combined with position embeddings to form the input representation matrix $X_t \in \mathbb{R}^{L \times d}$ (with $d = 768$). Subsequently, $X_t$ is passed through a language-specific Transformer Encoder (initialized with BERT weights), denoted as $f_{\theta_t}(\cdot)$. Similar to the video branch, the global feature vector representing the sentence, $z_t \in \mathbb{R}^d$, is obtained via average pooling along the sequence length:
\begin{equation}
z_t = \mathrm{Avg}\bigl(f_{\theta_t}(X_t)\bigr)
\end{equation}
\vspace{0.15cm}
\noindent \textbf{Contrastive Learning:}
To learn the multimodal correlation between the video actions and the textual descriptions, we employ the Symmetric Info Noise-Contrastive Estimation (InfoNCE) loss \citep{CLIP}. To ensure representation stability, the global feature vectors from both branches are L2-normalized onto the surface of a unit hypersphere prior to computing similarities: $\tilde{z}_v = z_v/\|z_v\|_2$ and $\tilde{z}_t = z_t/\|z_t\|_2$.

\noindent Given a mini-batch of $N$ (video, text) pairs, we optimize the model by averaging the video-to-text loss ($\mathcal{L}_{v \rightarrow t}$) and the text-to-video loss ($\mathcal{L}_{t \rightarrow v}$):
\begin{align}
\mathcal{L}_{v \rightarrow t} &= - \frac{1}{N} \sum_{i=1}^{N} \log \frac{\exp\left( \langle \tilde{z}_{v,i}, \tilde{z}_{t,i} \rangle / \tau \right)}{\sum_{j=1}^{N} \exp\left( \langle \tilde{z}_{v,i}, \tilde{z}_{t,j} \rangle / \tau \right)} \\
\mathcal{L}_{t \rightarrow v} &= - \frac{1}{N} \sum_{i=1}^{N} \log \frac{\exp\left( \langle \tilde{z}_{t,i}, \tilde{z}_{v,i} \rangle / \tau \right)}{\sum_{j=1}^{N} \exp\left( \langle \tilde{z}_{t,i}, \tilde{z}_{v,j} \rangle / \tau \right)} \\
\mathcal{L}_{\text{InfoNCE}} &= \frac{1}{2} \left( \mathcal{L}_{v \rightarrow t} + \mathcal{L}_{t \rightarrow v} \right)
\end{align}
where $\langle \cdot, \cdot \rangle$ denotes the dot product (representing the Cosine similarity between normalized vectors), and $\tau \in \mathbb{R}^+$ is a learnable temperature parameter used to scale the penalty for hard negatives.

\subsection{Few-Shot Prototypical Networks with Label Pairing}

Following the multimodal pre-training, DPSign-FL transitions to the downstream few-shot classification stage. To prevent overfitting on low-resource target domains, the Text Encoder is discarded, while the optimized Video Encoder is partially fine-tuned during episodic training.

\subsubsection{Label Pairing}
As introduced in the framework overview, DPSign-FL employs the Label Pairing strategy to synthesize sequential context, thereby mitigating the limitations of isolated gesture recognition. 

Mathematically, instead of exclusively processing a single isolated video $X \in \mathbb{R}^{T \times D_{in}}$ with a discrete label $y$, this strategy performs concatenation along the temporal axis between two independent video sequences $X_1 \in \mathbb{R}^{T_1 \times D_{in}}$ and $X_2 \in \mathbb{R}^{T_2 \times D_{in}}$:
\begin{equation}
X_{\text{pair}} = [X_1 \oplus X_2] \in \mathbb{R}^{(T_1 + T_2) \times D_{in}}
\label{eq:7}
\end{equation}
where $\oplus$ denotes the temporal concatenation operator. 

To ensure that the synthesized sequence approximates natural continuous signing, the selection of $X_2$ is not arbitrary. Instead, $X_2$ is sampled based on semantic and syntactic coherence with $X_1$, such that the resulting tuple $y_{\text{pair}} = (y_1, y_2)$ forms a linguistically valid bi-gram or phrase (e.g., pairing a subject with an action, such as \textit{"Toi"} [I] + \textit{"di hoc"} [go to school] from our TB-VSL dataset). However, for isolated signs that lack a semantically coherent match within the dataset vocabulary, they are retained as standalone video sequences $X$ without concatenation.

The input sequence, whether the concatenated $X_{\text{pair}}$ or the retained isolated video $X$, is subsequently fed into DPSign-FL's partially fine-tuned Video Encoder branch $f_{\theta_v}(\cdot)$ for feature extraction. By processing this natural physical discontinuity at the boundary between $X_1$ and $X_2$ (when paired), the extracted global feature implicitly captures the cross-boundary correlations. This resulting representation is then utilized by the Prototypical Networks to construct distance metrics based on sequential context, enabling effective disambiguation of kinematic homophenes during few-shot classification.

\subsubsection{Prototypical Architecture}
After the input data (either the concatenated $X_{\text{pair}}$ or the retained isolated video $X$) is passed through the visual encoding branch $f_{\theta_v}(\cdot)$, it is mapped into global feature vectors $z_v$ within a $d$-dimensional metric space ($d=768$). To perform classification given a limited number of samples, we employ the Prototypical Networks architecture \citep{snell2017prototypical}.

This few-shot learning algorithm operates on the principles of metric learning. Specifically, in an $N$-way $K$-shot learning scenario, let the support set for class $c$ be denoted as $S_c$, containing $K$ data samples. The \textit{prototype} $p_c \in \mathbb{R}^d$ representing class $c$ is defined as the mean vector of the embedded support points belonging to its class:
\begin{equation}
    p_c = \frac{1}{|S_c|} \sum_{X_i \in S_c} f_{\theta_v}(X_i)
\end{equation}

For an unlabeled query sample $X_q$, the original Prototypical Networks \citep{snell2017prototypical} typically employ the Squared Euclidean distance as the similarity metric. However, for sign language data comprising kinematic sequences of variable temporal lengths, the magnitude of the feature vectors is frequently inconsistent, leading to geometric bias. Consequently, we replace the Euclidean distance with Cosine Similarity \citep{vinyals2016matching}. The Cosine similarity between the query feature vector $z_q = f_{\theta_v}(X_q)$ and the prototype $p_c$ is calculated as the dot product of the two L2-normalized vectors:
\begin{equation}
    S_{cos}(z_q, p_c) = \frac{z_q \cdot p_c}{\|z_q\|_2 \|p_c\|_2}
\end{equation}
where $\|z_q\|_2$ and $\|p_c\|_2$ represent the L2 norms of the query vector and the prototype vector, respectively. This refinement constrains the representation space to a unit hypersphere, forcing the model to focus on angular divergence rather than vector magnitude, thereby enhancing robustness against noise \citep{pham2025image}.

Finally, a Softmax function over the Cosine similarities produces the predicted probability distribution of the query sample $X_q$ belonging to class $c$:
\begin{equation}
    P(y_q = c \mid X_q) = \frac{\exp\bigl(\gamma \cdot S_{cos}(z_q, p_c)\bigr)}{\sum_{c'} \exp\bigl(\gamma \cdot S_{cos}(z_q, p_{c'})\bigr)}
\end{equation}
Note that since $S_{cos} \in [-1, 1]$, we introduce a learnable scale factor $\gamma \in \mathbb{R}^+$ to adjust the sharpness of the Softmax distribution, which prevents the vanishing gradient phenomenon.

The entire system is optimized via episodic training, wherein the Cross-Entropy Loss $\mathcal{L} = -\log P(y_q = c \mid X_q)$ is utilized to update the weights of the encoder $f_{\theta_v}(\cdot)$, pulling the query vector closer to the prototype of its target class while pushing it away from the prototypes of all other classes.
\section{Dataset}
To evaluate the proposed framework, we conduct experiments across four distinct sign language datasets (detailed statistics are provided in Table~\ref{tab:datasets}). One large-scale dataset is utilized for the multimodal pre-training phase to establish a joint embedding space aligning text and video. The remaining three datasets, which feature different linguistic characteristics and recording environments, serve to assess the model's generalization capabilities in the downstream Few-Shot SLR task.

\subsection{Pre-training Dataset}
\noindent\textbf{ASL Citizen} \citep{desai2023aslcitizen}: A large-scale, crowdsourced Isolated SLR dataset comprising 83,399 videos across 2,731 gloss classes, performed by 52 signers of American Sign Language (ASL) \citep{ethnologue2024sign}. Unlike datasets recorded in controlled laboratory environments, ASL Citizen contains natural variations in background, lighting conditions, and camera angles. Leveraging this scale and environmental diversity, we employ ASL Citizen to pre-train both the Video Encoder and the Text Encoder, enabling the model to acquire stable and discriminative kinematic features prior to the knowledge transfer phase.

\subsection{Few-Shot Evaluation Datasets}
\noindent\textbf{WLASL} \citep{li2020wlasl}: Currently one of the largest ASL vocabulary datasets, containing 21,083 videos covering 2,000 distinct gloss classes. WLASL is aggregated from various in-the-wild video sources, featuring diverse signing styles and significant visual variations. We employ this dataset as the primary benchmark to evaluate the robustness of our Prototypical Networks \citep{snell2017prototypical} against domain shifts.

\vspace{0.2cm}
\noindent\textbf{LSA64} \citep{ronchetti2016lsa64}: The Argentinian Sign Language dataset consists of 3,200 videos spanning 64 gloss classes, performed by 10 non-expert signers. Each gloss is repeated 5 times by every signer under differing illumination conditions (indoor and outdoor) \citep{charuka2023sign}. Despite its smaller vocabulary scale, LSA64 serves as a standard benchmark to evaluate the classification accuracy of few-shot recognition algorithms.

\vspace{0.2cm}
\noindent\textbf{Text-Based Vietnamese Sign Language (TB-VSL):} To demonstrate the practical applicability of our few-shot learning strategy on a true low-resource language, we introduce the newly collected TB-VSL dataset. This dataset comprises 12,635 video samples encompassing 100 foundational vocabulary classes used in daily communication. Notably, it stands as the first Vietnamese Sign Language dataset annotated with fine-grained dynamic physical descriptions. It serves as our primary benchmark to evaluate the cross-lingual transfer efficacy of the proposed model under real-world conditions. To foster community-driven research, this dataset will be made publicly available for non-commercial academic purposes upon acceptance of this manuscript

\begin{table}[htbp]
    \caption{Detailed statistics of the datasets utilized in the experiments.}
    \label{tab:datasets}
    \centering
    \footnotesize
    \renewcommand{\arraystretch}{1.2}
    \resizebox{\linewidth}{!}{%
    \begin{tabular}{llcc}
        \toprule
        \textbf{Dataset} & \textbf{Language} & \textbf{Classes} & \textbf{Samples} \\
        \midrule
        ASL Citizen \citep{desai2023aslcitizen} & ASL (USA) & 2,731 & 83,399 \\
        WLASL \citep{li2020wlasl} & ASL (USA) & 2,000 & 21,083 \\
        LSA64 \citep{ronchetti2016lsa64} & LSA (Argentina) & 64 & 3,200 \\
        \textbf{TB-VSL (Ours)} & \textbf{VSL (Vietnam)} & \textbf{100} & \textbf{12,635} \\
        \bottomrule
    \end{tabular}%
    }
\end{table}
\section{Experimental Results}

\subsection{Experimental Setup}
The proposed model is implemented using the open-source deep learning framework PyTorch \citep{paszke2019pytorch}. All training and inference procedures are executed on a server equipped with an NVIDIA RTX 5090 GPU to accommodate the computational demands of the Transformer architecture. To optimize the network weights, we employ the Adam optimizer \citep{kingma2015adam} (with an initial learning rate of $1 \times 10^{-4}$) coupled with a learning rate decay scheduler. The experimental protocol is configured into two distinct phases:

\vspace{0.2cm}
\noindent\textbf{Pre-training Phase:} 
The model undergoes contrastive learning on the large-scale ASL Citizen dataset (Table~\ref{tab:datasets}). This process is conducted for 25 epochs with a batch size set to 256. For the InfoNCE objective, a large batch size is crucial for providing a sufficient pool of negative samples, generating the necessary geometric constraints to shape the feature representation space effectively.

\vspace{0.2cm}
\noindent\textbf{Few-Shot Fine-tuning Phase:} 
Following pre-training, the Video Encoder is retained and subjected to partial fine-tuning for few-shot classification on three target datasets: WLASL, LSA64, and TB-VSL (Table~\ref{tab:datasets}). The Prototypical Networks framework is configured according to the standard $N$-way $K$-shot setting (specifically, $5$-way $5$-shot). To ensure statistical reliability and minimize evaluation variance, the inference algorithm is iteratively executed over 1,000 independently sampled random episodes for each dataset. The final classification performance is reported as the mean accuracy across all 1,000 episodes.

\subsection{Results}
Our experimental framework is designed to address the following three core Research Questions (RQs):

\begin{itemize}
    \item \textbf{RQ1 (Ablation Studies):} How do the proposed core components (Dynamic Descriptive Text, Label Pairing, and Cosine Distance Metric) independently contribute to optimizing the representation space and disentangling kinematic ambiguity?
    \item \textbf{RQ2 (State-of-the-Art Comparison):} How does the overall performance of the proposed framework compare against current leading Sign Language Recognition (SLR) models?
    \item \textbf{RQ3 (Qualitative Analysis):} How is the model's capacity to separate kinematic homophenes manifested through qualitative analysis on hard episodes?
\end{itemize}

\subsubsection{RQ1: Ablation Studies on Core Components}
To answer RQ1, we systematically analyze the independent impact of each core module within the proposed architecture across three aspects: (1) Text Representation, (2) Sequential Context Generation Strategy, and (3) Distance Metric.

\vspace{0.2cm}
\noindent \textbf{1. Effectiveness of Dynamic Descriptive Text vs. Static Gloss:}
We compare the model pre-trained with conventional static single gloss labels against our proposed Dynamic Descriptive Text method. The quality of the representation space is evaluated via a Cross-modal Retrieval task on the ASL Citizen dataset. Table~\ref{tab:rq1_retrieval} demonstrates consistent improvements across all evaluation thresholds. In the Text-to-Video (T2V) retrieval task, Precision@1 increases from $73.95\%$ to $79.47\%$. Notably, the V2T R@10 metric achieves $85.27\%$. This enhancement stems from addressing the gloss bottleneck. By providing a detailed descriptive stream, the system forces the Video Encoder to attend to fine-grained motion trajectories, yielding a more discriminative representation space compared to matching against discrete vocabularies.

\begin{table*}[tbp]
    \centering
    \caption{Cross-modal retrieval performance comparison (\%) between Static Gloss and Dynamic Text on the ASL Citizen dataset.}
    \label{tab:rq1_retrieval}
    \renewcommand{\arraystretch}{1.2}
    \setlength{\tabcolsep}{12pt}
    \begin{tabular}{l ccc ccc}
        \toprule
        \multirow{2}{*}{\textbf{Text Representation}} & \multicolumn{3}{c}{\textbf{Text-to-Video (T2V)}} & \multicolumn{3}{c}{\textbf{Video-to-Text (V2T)}} \\
        \cmidrule(lr){2-4} \cmidrule(lr){5-7}
        & \textbf{P@1} & \textbf{P@5} & \textbf{P@10} & \textbf{R@1} & \textbf{R@5} & \textbf{R@10} \\
        \midrule
        Static Gloss & 73.95 & 63.31 & 51.72 & 42.20 & 73.71 & 82.31 \\
        \textbf{Dynamic Text (Ours)} & \textbf{79.47} & \textbf{67.72} & \textbf{55.56} & \textbf{47.27} & \textbf{77.70} & \textbf{85.27} \\
        \midrule
        \textit{Improvement ($\Delta$)} & {\textbf{+5.52}} & {\textbf{+4.41}} & {\textbf{+3.84}} & {\textbf{+5.07}} & {\textbf{+3.99}} & {\textbf{+2.96}} \\
        \bottomrule
    \end{tabular}
\end{table*}

\begin{figure*}[tbp]
    \centering
    \includegraphics[width=\textwidth]{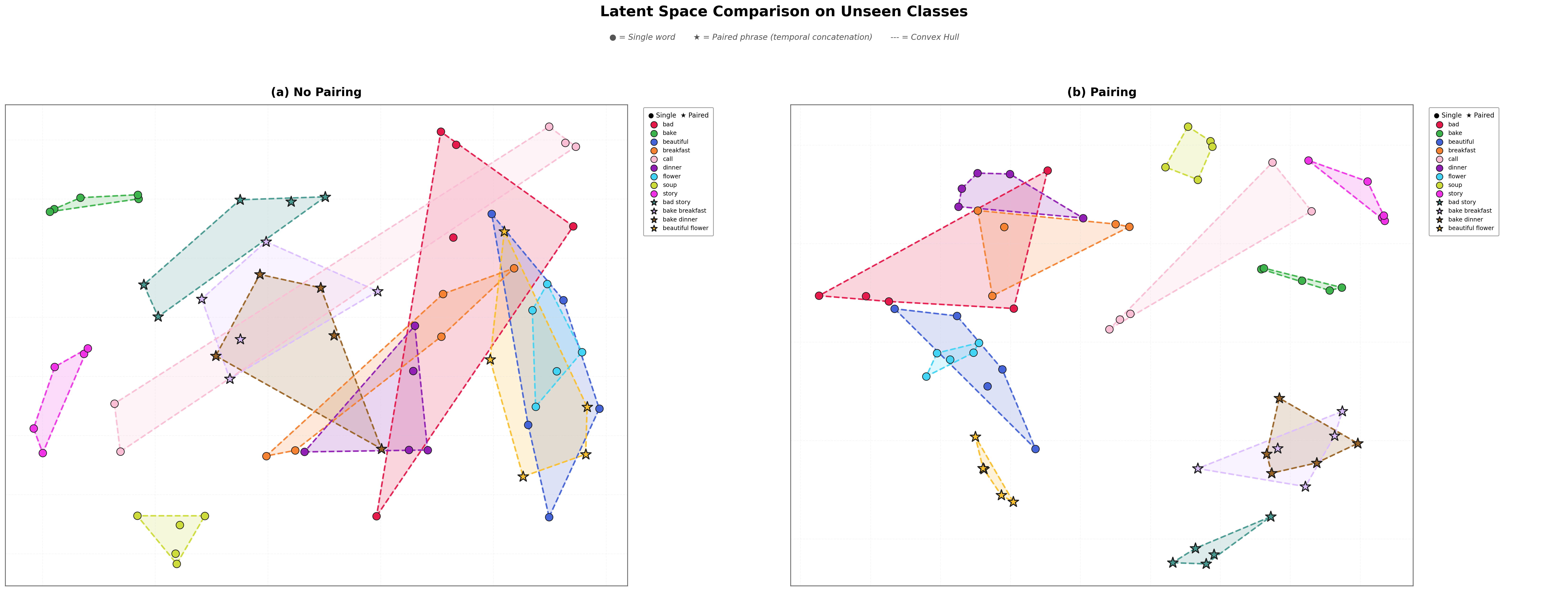}
    \caption{t-SNE visualization of the embedding space. Left: Kinematic homophene classes exhibit severe overlap. Right: Label Pairing establishes sharper decision boundaries by introducing sequential context.}
    \label{fig:cm}
\end{figure*}

\vspace{0.2cm}
\noindent \textbf{2. Impact of the Label Pairing Strategy:} 
To quantify the contribution of the Label Pairing strategy in enhancing sequential boundary awareness, we conduct a comparative evaluation against the traditional isolated vocabulary training method (Isolated SLR). The results presented in Table~\ref{tab:rq2_label_pairing} confirm improvements across three dimensions:
\begin{itemize}
    \item \textit{Robustness:} In the in-the-wild WLASL setting ($5$-way $5$-shot), label pairing introduces a synthetic sequential context that boosts accuracy from $83.89\%$ to $88.11\%$ ($+4.22\%$).
    \item \textit{Scalability:} Under the more challenging $7$-way $5$-shot scenario, the paired method maintains its performance at $83.40\%$ (compared to $78.92\%$ for the isolated baseline). The regularizing effect on the decision boundary is visually corroborated via t-SNE analysis in Figure~\ref{fig:cm}.
    \item \textit{Low-Resource Optimization:} On TB-VSL ($7$-way $7$-shot) and LSA64 ($3$-way $3$-shot), the accuracy reaches $96.67\%$ and $99.12\%$, respectively.
\end{itemize}

\begin{table*}[tbp]
    \centering
    \caption{Few-shot classification performance comparison (\%) between the traditional Isolated method and the proposed Paired strategy.}
    \label{tab:rq2_label_pairing}
    \renewcommand{\arraystretch}{1.2}
    \setlength{\tabcolsep}{10pt}
    \begin{tabular}{l l cc cc cc}
        \toprule
        \multirow{2}{*}{\textbf{Dataset}} & \multirow{2}{*}{\textbf{Setting}} 
        & \multicolumn{2}{c}{\textbf{3-way}} 
        & \multicolumn{2}{c}{\textbf{5-way}} 
        & \multicolumn{2}{c}{\textbf{7-way}} \\
        \cmidrule(lr){3-4} \cmidrule(lr){5-6} \cmidrule(lr){7-8}
        & & \textbf{2-shot} & \textbf{3-shot} 
        & \textbf{3-shot} & \textbf{5-shot} 
        & \textbf{5-shot} & \textbf{7-shot} \\
        \midrule
        \multirow{3}{*}{\textbf{WLASL}}   
        & Isolated (Baseline)  & 86.37 & 88.42 & 80.62 & 83.89 & 78.92 & 79.85 \\
        & \textbf{Paired (Ours)} & \textbf{89.28} & \textbf{91.13} & \textbf{84.49} & \textbf{88.11} & \textbf{83.40} & \textbf{84.68} \\
        \cmidrule(lr){2-8}
        & \textit{Improvement} & \textbf{+2.91} & \textbf{+2.71} & \textbf{+3.87} & \textbf{+4.22} & \textbf{+4.48} & \textbf{+4.83} \\
        \midrule
        \multirow{3}{*}{\textbf{TB-VSL}} 
        & Isolated (Baseline)  & 96.60 & 97.46 & 95.51 & 96.44 & 95.35 & 95.87 \\
        & \textbf{Paired (Ours)} & \textbf{97.32} & \textbf{98.49} & \textbf{96.65} & \textbf{97.08} & \textbf{96.29} & \textbf{96.67} \\
        \cmidrule(lr){2-8}
        & \textit{Improvement} & \textbf{+0.72} & \textbf{+1.03} & \textbf{+1.14} & \textbf{+0.64} & \textbf{+0.94} & \textbf{+0.80} \\
        \midrule
        \multirow{3}{*}{\textbf{LSA64}}    
        & Isolated (Baseline)  & 97.53 & 97.93 & 96.32 & 97.02 & 95.92 & 96.46 \\
        & \textbf{Paired (Ours)} & \textbf{98.84} & \textbf{99.12} & \textbf{97.99} & \textbf{98.48} & \textbf{97.56} & \textbf{97.90} \\
        \cmidrule(lr){2-8}
        & \textit{Improvement} & \textbf{+1.31} & \textbf{+1.19} & \textbf{+1.67} & \textbf{+1.46} & \textbf{+1.64} & \textbf{+1.44} \\
        \bottomrule
    \end{tabular}
\end{table*}

% Hình dàn 2 cột

\vspace{0.2cm}
\noindent \textbf{3. Impact of the Distance Metric in Prototypical Networks:}
Finally, we benchmark three distance metrics: Manhattan ($L_1$), Euclidean ($L_2$), and Cosine. Table~\ref{tab:distance_metric_comparison} demonstrates the effectiveness of the Cosine metric (achieving $84.49\%$ on WLASL $5$-way $3$-shot). This performance gap is rooted in the physical nature of sign language: motion magnitude is highly dependent on individual signing styles. Magnitude-based metrics like Euclidean are sensitive to this variance. Conversely, the angular correlation measured by Cosine neutralizes the magnitude factor, allowing the model to focus on the spatial trajectory morphology, thereby ensuring robustness against domain shifts.
\begin{table*}[tbp]
    \centering
    \caption{Accuracy comparison (\%) of different distance metrics in the Few-Shot setting.}
    \label{tab:distance_metric_comparison}
    \renewcommand{\arraystretch}{1.2}
    \setlength{\tabcolsep}{6pt}
    \resizebox{\textwidth}{!}{%
    \begin{tabular}{l cccccc}
        \toprule
        \multirow{2}{*}{\textbf{Dataset}}
        & \multicolumn{2}{c}{\textbf{Manhattan ($L_1$)}}
        & \multicolumn{2}{c}{\textbf{Euclidean ($L_2$)}}
        & \multicolumn{2}{c}{\textbf{Cosine (Ours)}} \\
        \cmidrule(lr){2-3} \cmidrule(lr){4-5} \cmidrule(lr){6-7}
        & \textbf{3-way 2-shot} & \textbf{5-way 3-shot}
        & \textbf{3-way 2-shot} & \textbf{5-way 3-shot}
        & \textbf{3-way 2-shot} & \textbf{5-way 3-shot} \\
        \midrule
        \textbf{WLASL} & 88.37 & 82.01 & 88.23 & 83.97 & \textbf{89.28} & \textbf{84.49} \\
        \textbf{TB-VSL}   & 96.77 & 94.90 & 96.61 & 94.37 & \textbf{97.32} & \textbf{96.65} \\
        \textbf{LSA64} & 98.58 & 96.49 & 98.17 & 95.67 & \textbf{98.84} & \textbf{97.99} \\
        \bottomrule
    \end{tabular}%
    }
\end{table*}

\subsubsection{RQ2: State-of-the-Art Comparison}
To evaluate the generalization capability of our framework, we benchmark DPSign-FL against current SOTA models under two scenarios: an international benchmark dataset (WLASL) and a real-world, low-resource sign language environment (TB-VSL). All baseline results are extracted directly from their original publications.

\vspace{0.2cm}
\noindent\textbf{1. Evaluation on the WLASL Benchmark:}
Table~\ref{tab:wlasl_sota_comparison} presents the results on the WLASL dataset. Our method achieves $77.95\%$ (1-shot) and $88.11\%$ (5-shot), establishing a new SOTA. When compared against the advanced graph-based model LSTM-GNN \citep{lstmgnn}, our framework demonstrates a $+21.80\%$ absolute improvement in the 1-shot setting. This performance gap underscores the advantage of integrating Multimodal Pre-training (leveraging generalized knowledge from ASL Citizen) prior to the Few-Shot phase. It demonstrates that learning a joint vision-language representation space beforehand provides a stronger foundation than models trained strictly from scratch on scarce data.

\vspace{0.2cm}
\noindent\textbf{2. Evaluation on Low-Resource TB-VSL:}
In addition to WLASL, Table~\ref{tab:vsl_comparison} details the performance on the TB-VSL dataset. The proposed method outperforms the RGB-based models, largely due to the inherent noise robustness of skeleton data. 

Notably, a consistent observation occurs when comparing our model to ProtoSign \citep{charuka2023sign}---an advanced baseline that also utilizes Prototypical Networks on skeleton data. In the 1-shot setting, our system achieves $92.82\%$, slightly underperforming against ProtoSign's $93.00\%$. This outcome aligns with theoretical expectations: in a strict 1-shot scenario, the Label Pairing strategy lacks the necessary sample volume to simulate a cohesive sequential context. However, as the number of support samples increases, our model leverages the paired context, achieving $96.65\%$ (3-shot) and $97.08\%$ (5-shot).

\vspace{0.2cm}
\noindent\textbf{Comprehensive Analysis:} 
The strong performance across all $\ge 3$-shot scenarios stems from fundamental architectural differences. While previous models predominantly rely on unimodal vision and process isolated labels, our approach benefits from two key factors: (1) Multimodal Knowledge: Pre-training with dynamic descriptive texts allows the direct injection of physical trajectory knowledge; and (2) Sequential Boundary Awareness: The Label Pairing strategy actively generates a synthetic sequential context, enabling the model to delineate sharper decision boundaries when sufficient samples are available, effectively mitigating the issue of kinematic ambiguity.

% Queue the large qualitative figure early so it stays with the results.
\begin{figure*}[tbp]
    \centering
    \includegraphics[width=\textwidth]{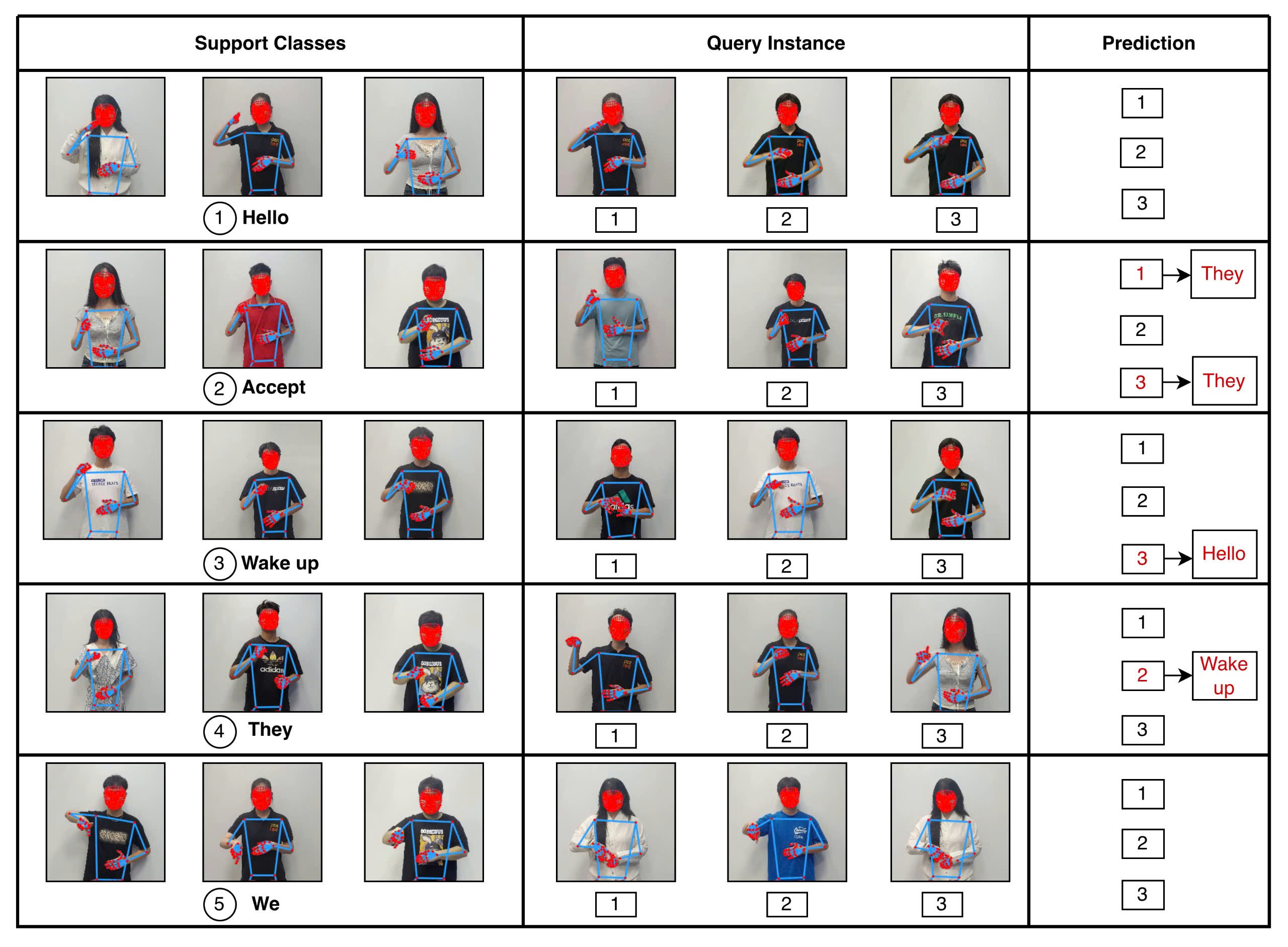}
    \caption{Visualization of a hard episode comprising kinematic homophenes that are highly susceptible to misclassification.}
    \label{fig:Qualitative}
\end{figure*}

\begin{table}[htbp]
\centering
\caption{Few-shot recognition performance comparison on the WLASL dataset (5-way setting). Baseline results are extracted from \citep{lstmgnn}.}
\label{tab:wlasl_sota_comparison}
\renewcommand{\arraystretch}{1.2}
\resizebox{0.98\linewidth}{!}{%
\begin{tabular}{lcc}
\toprule
\textbf{Method} & \textbf{1-shot (\%)} & \textbf{5-shot (\%)} \\
\midrule
\textit{\textbf{Metric-based}} & & \\
Matching Net \citep{matchingnet} & 41.22 & 50.26 \\
Prototypical Net \citep{protonet} & 47.61 & 65.13 \\
Relation Net \citep{relationnet} & 45.26 & 63.21 \\
\midrule
\textit{\textbf{Meta-based}} & & \\
MAML \citep{maml} & 46.21 & 59.15 \\
Dynamic Net \citep{dynamicnet} & 54.21 & 70.21 \\
\midrule
\textit{\textbf{Graph-based}} & & \\
GNN \citep{gnn2} & 52.02 & 63.89 \\
LSTM-GNN \citep{lstmgnn} & 56.15 & 73.26 \\
\midrule
\textbf{DPSign-FL (Ours)} & \textbf{77.95} & \textbf{88.11} \\
\bottomrule
\end{tabular}%
}
\end{table}

\begin{table}[htbp]
\centering
\caption{Few-shot recognition performance comparison (5-way setting) on the TB-VSL dataset.}
\label{tab:vsl_comparison}
\renewcommand{\arraystretch}{1.2}
\setlength{\tabcolsep}{6pt}
\resizebox{\linewidth}{!}{%
\begin{tabular}{llccc}
\toprule
\textbf{Method} & \textbf{Modality} & \textbf{1-shot (\%)} & \textbf{3-shot (\%)} & \textbf{5-shot (\%)} \\
\midrule
Dynamic Net \citep{dynamicnet} & RGB & 72.30 & 80.23 & 82.76 \\
MM Net \citep{mm_net}           & RGB & 79.74 & 89.05 & 91.51 \\
MAML \citep{maml}              & RGB & 85.66 & 93.60 & 94.14 \\
TPN \citep{tpn}                & RGB & 86.33 & 94.36 & 96.74 \\
ProtoSign \citep{charuka2023sign}& Skeleton & \textbf{93.00} & 96.00 & 96.40 \\
\midrule
\textbf{DPSign-FL (Ours)} & Skeleton & 92.82 & \textbf{96.65} & \textbf{97.08} \\
\bottomrule
\end{tabular}%
}
\end{table}

\subsubsection{RQ3: Qualitative Analysis on Hard Episodes}
To evaluate the boundaries of the learned metric space, we examine a hard episode under the $5$-way $5$-shot setting. The support set for this episode is sampled from the TB-VSL dataset, comprising five classes that exhibit a high degree of kinematic similarity (kinematic homophenes) and were unseen during the pre-training phase: \textit{Hello}, \textit{Accept}, \textit{Wake up}, \textit{They}, and \textit{We} (Figure~\ref{fig:Qualitative}).

An analysis of the misclassified cases, based on the feature matching results (Table~\ref{tab:hard_episode_analysis}), reveals two key findings:

\begin{itemize}
    \item \textbf{Cluster Structure Preservation:} Despite misclassifications in certain queries, the Cosine similarity between the query and its Ground Truth (GT) remains high ($\ge 0.90$). This demonstrates that the representational capacity of the video encoder is preserved; it successfully maps the query sample in close proximity to its corresponding class prototype. The errors stem primarily from the geometric density of the closely related cluster centers.
    \item \textbf{Marginal Boundary Error:} This phenomenon is evident when the Cosine delta between the ground truth and the predicted label is extremely small (e.g., for query \textit{They2}, $\Delta = 0.0022$). This empirically validates the inherent kinematic ambiguity of sign language, where classes such as \textit{Accept} and \textit{They} share nearly identical motion trajectories.
\end{itemize}

\begin{table}[htbp]
\centering
\caption{Feature matching analysis within the extracted hard episode (5-way 5-shot setting).}
\label{tab:hard_episode_analysis}
\renewcommand{\arraystretch}{1.2}
\resizebox{\linewidth}{!}{%
\begin{tabular}{lllccl}
\toprule
\textbf{Query} & \textbf{GT} & \textbf{Pred} & \textbf{Cos(GT)} & \textbf{Cos(Pred)} & \textbf{Result} \\ 
\midrule
Accept1 & Accept & They & 0.9204 & 0.9579 & \textbf{Wrong} \\
Accept3 & Accept & They & 0.8785 & 0.9639 & \textbf{Wrong} \\
Wakeup3 & Wake up & Hello & 0.9076 & 0.9531 & \textbf{Wrong} \\ 
They2 & They & Wake up & 0.9277 & 0.9299 & \textbf{Wrong} \\
\bottomrule
\end{tabular}%
}
\end{table}
\section{Conclusion}

We presented DPSign-FL, a multimodal framework for Few-Shot Sign Language Recognition (SLR) designed to address two primary challenges: information asymmetry and kinematic ambiguity. By replacing sparse static gloss labels with dense semantic supervision derived from \textit{dynamic descriptive texts}, our model achieves robust cross-modal feature alignment. Furthermore, we introduced the \textit{Label Pairing} strategy integrated within a Cosine-based Prototypical Network. This mechanism explicitly synthesizes sequential context, enforces boundary awareness, and effectively disambiguates kinematic homophenes. Extensive evaluations demonstrate that DPSign-FL establishes new state-of-the-art performance on benchmark datasets (WLASL, LSA64, and TB-VSL) in few-shot settings.

Additionally, we introduced the Text-Based Vietnamese Sign Language (TB-VSL) dataset, the first VSL dataset annotated with fine-grained physical descriptions, validating our framework's cross-lingual transferability in a low-resource setting. Future work will focus on expanding the TB-VSL dataset with a more diverse demographic of signers, as well as improving the generalization, accuracy, reliability, scalability, and robustness of the DPSign-FL model. 

\section*{Declaration of generative AI and AI-assisted technologies in the manuscript preparation process}
During the preparation of this work the authors used ChatGPT/Claude in order to improve language and readability. After using this tool/service, the authors reviewed and edited the content as needed and take full responsibility for the content of the published article.

\begingroup
\small
\setlength{\bibsep}{2pt plus 1pt minus 1pt}
\bibliographystyle{unsrtnat}
\bibliography{references}
\endgroup

\end{document}